\documentclass[letterpaper]{article} 
\usepackage[preprint]{aaai2027}
\usepackage[hyphens]{url}  
\usepackage{graphicx} 
\usepackage{natbib}  
\usepackage{caption} 
\usepackage{booktabs}
\usepackage{multirow}
\usepackage{amsmath,amsfonts,amsthm}
\usepackage{algorithm}
\usepackage{algorithmic}

\newtheorem{assumption}{Assumption}
\newtheorem{proposition}{Proposition}
\newtheorem{corollary}{Corollary}
\title{IGAS: Imagination-Guided Automated Attack Search for World Models}
\author{
Junjian Zhang\textsuperscript{\rm 1,4},
Hao Tan\textsuperscript{\rm 2,3},
Ruonan Li\textsuperscript{\rm 3},
Zhiyang Cui\textsuperscript{\rm 2},\\
Dong Zhu\textsuperscript{\rm 1,4},
Aiping Li\textsuperscript{\rm 1,4}\corresponding,
Zhaoquan Gu\textsuperscript{\rm 2,3}\corresponding
}
\affiliations{
\textsuperscript{\rm 1}National University of Defense Technology, Changsha, China\\
\textsuperscript{\rm 2}Harbin Institute of Technology, Shenzhen, China\\
\textsuperscript{\rm 3}Peng Cheng Laboratory, Shenzhen, China\\
\textsuperscript{\rm 4}National Key Laboratory of Advanced Communication Networks, Shijiazhuang, China\\
zhangjunjian24@nudt.edu.cn, 23b951016@stu.hit.edu.cn, lirn@pcl.ac.cn, 25s151081@stu.hit.edu.cn,\\
zhud@nudt.edu.cn, liaiping@nudt.edu.cn, guzhaoquan@hit.edu.cn\\[0.5em]
\textit{Accepted at the 41st AAAI Conference on Artificial Intelligence (AAAI-27).}
}

\begin{document}

\maketitle
\pagestyle{plain}
\thispagestyle{plain}

\begin{abstract}
World-model agents have achieved strong performance across a broad range of control tasks, yet their adversarial robustness remains underexplored.
Compared with conventional policy models, their more complex architectures expose a broader attack surface, offering more candidate targets while making effective targets harder to identify.
Moreover, attack configurations selected solely through evaluations in the actual environment can miss stronger alternatives, leaving room to improve attack strength.
To address these challenges, we introduce Imagination-Guided Automated Attack Search (IGAS).
Its World-Model Attack Configuration Library (WACL) systematically enumerates attackable targets across the world-model pipeline and organizes them with standard attacks and parameter domains into a comprehensive configuration library.
Quota-Balanced Adaptive Search (QBAS) combines Imagination-Guided Candidate Screening (IGCS) with real-environment evaluation to identify more efficient and stronger attack configurations under a finite evaluation budget.
We evaluate IGAS by attacking four world-model agents on tasks from the DeepMind Control Suite (DMC) and MetaWorld.
IGAS improves mean Utility over the automated attack-search baseline by 24.2\% on DMC and 26.4\% on MetaWorld. It also improves aggregate DMC reward drop and all reported MetaWorld attack-effect measures.
Objective-selection and search-efficiency results show how architecture-aware targets and imagination support finite-budget robustness evaluation.
\end{abstract}

\section{Introduction}

World-model agents perform strongly across visual control and robotic manipulation \citep{ha2018world,hafner2020dreamer,hafner2025mastering}, but their adversarial robustness remains underexplored.
Evaluating these agents under adversarial observations is important for understanding the security of world-model control pipelines.

Existing adversarial evaluation for world-model agents follows two complementary directions.
ARB4WM \citep{zhang2026arb4wm} defines white-box objectives for failures in the policy, value function, latent state, and RSSM dynamics.
Its fixed protocols support component-level diagnosis but require targets and configurations to be specified in advance.
WMAttack \citep{guo2026wmattack} instead searches attack families and hyperparameters using retrieval and real-rollout feedback.
Its library includes a physics-conditioned world-model attack, while its outer search relies on real-rollout feedback to assess candidate configurations.

Two features make configuration search for world models difficult.
First, encoders, latent dynamics, prediction heads, and actors expose distinct attack targets. The most effective target can vary with the task and victim, and combining targets with attack hyperparameters creates a large search space.
Second, each closed-loop evaluation measures only the tested configuration. Under a fixed budget, a search driven by real rollouts alone has little information about unevaluated candidates.

\begin{figure*}[t]
\centering
\includegraphics[width=\textwidth]{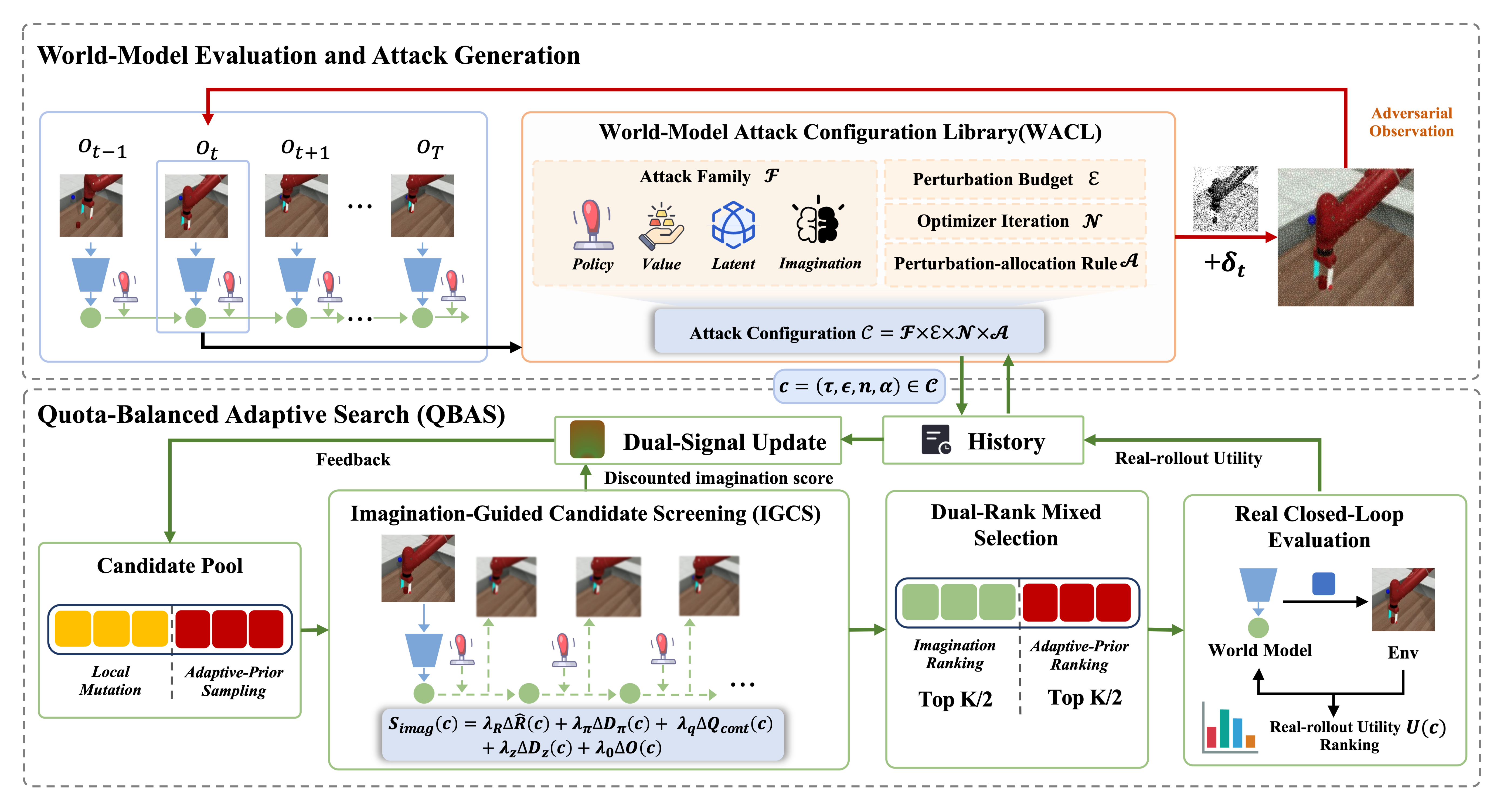}
\caption{Overview of IGAS. WACL provides standard attacks and objectives derived from the world-model pipeline. QBAS forms equal local-mutation and adaptive-prior quotas. Within QBAS, IGCS simulates candidate effects in latent imagination, and dual-rank selection assigns $K/2$ real-evaluation slots to each of the imagination and adaptive-prior rankings. Real Utility and discounted imagination scores update the in-memory proposal prior, while real evaluated trials are written to a persistent history store for retrieval and warm-starting in later searches.}
\label{fig:igas_overview}
\end{figure*}

To address these challenges, we introduce Imagination-Guided Automated Attack Search (IGAS), shown in Figure~\ref{fig:igas_overview}. Its World-Model Attack Configuration Library (WACL) organizes objectives, standard attacks, and parameter domains. Quota-Balanced Adaptive Search (QBAS) balances local and prior-guided proposals. Its Imagination-Guided Candidate Screening (IGCS) module compares clean and adversarial latent rollouts to prioritize candidates for real evaluation. Both signals refine the prior. Real Utility determines the final configuration. With the same evaluation budget as WMAttack, IGAS achieves higher mean Utility and reward drop on both benchmarks.

In summary, we make the following contributions.
\begin{itemize}
    \item We formulate architecture-aware automated attack search over policy, value, latent-state, RSSM, and imagined-outcome objectives, and organize the resulting attacks and parameter domains in WACL.
    \item We propose QBAS to combine persistent real-trial history with online real and imagined feedback. Its IGCS module simulates candidate effects with short latent rollouts, while source quotas preserve both local and prior-guided proposals.
    \item Across 80 model--task pairs under a 16-evaluation budget, IGAS improves attack Utility and search efficiency over WMAttack. Objective-selection and ablation results further support WACL's architecture-aware objectives, imagination screening, and history reuse.
\end{itemize}

\section{Related Work}

\subsection{World Models for Control}
World models learn latent dynamics for prediction, planning, and policy optimization from high-dimensional observations \citep{ha2018world,hafner2019planet,hafner2020dreamer,hafner2020mastering,hafner2025mastering,micheli2023iris,hansen2024tdmpc2}.
Dreamer-Pro, R2-Dreamer, and contrastive variants modify how these representations are learned \citep{deng2022dreamerpro,morihira2026r2,oord2018representation}, but all four victims studied here map encoder features through recurrent states, prediction heads, imagined rollouts, and an actor.
These shared strengths also define the two resources used by IGAS: structured internal signals for attack objectives and latent dynamics for attack simulation.

\subsection{Adversarial Evaluation for World Models}
Adversarial examples are well established in supervised learning \citep{szegedy2013intriguing,goodfellow2015explaining,madry2018towards,papernot2017practical,chen2020hopskipjumpattack,croce2021robustbench}.
In RL, observation attacks can alter the current action, subsequent state distribution, and accumulated return \citep{huang2017adversarial,kos2017delving,behzadan2017robustness,lin2017tactics,gleave2020adversarial,zhang2020robust}.
Most formulations treat the victim primarily as a policy network, whereas world-model perturbations can first corrupt latent-state estimation and imagined dynamics \citep{zhang2026hallucination,duan2026trap,radji2025confuse}.

ARB4WM makes this distinction explicit by defining white-box objectives for policy, value, latent-state, and RSSM-dynamics failures in Dreamer-family agents \citep{zhang2026arb4wm}.
Its fixed optimizer, iteration, and temporal-exposure protocols support component-level diagnosis, but do not address task- and victim-specific configuration search.
PA-AD \citep{sun2022strongest} learns policy perturbation directions and uses an actor to realize them through observation perturbations. IGAS addresses configuration search over a finite library of world-model objectives.
WMAttack searches attack families and hyperparameters under a finite budget using retrieval and real-rollout feedback \citep{guo2026wmattack}, making it the closest baseline.
IGAS instead organizes search around the victim architecture. Internal pipeline signals define attack objectives, short-horizon imagination scores candidates, and QBAS combines imagined and real feedback through source quotas and dual-rank selection.

\section{Problem Formulation}

Let $M_\theta=(\phi_\theta,f_\theta,\pi_\theta,v_\theta,r_\theta,d_\theta)$ denote a frozen agent with encoder, latent dynamics, actor, value head, reward head, and continuation head, respectively.
We consider a white-box attacker with access to these components but not to the environment dynamics.
This access exposes both resources used by IGAS: $\phi_\theta$ and the downstream heads define internal attack targets, while $f_\theta$ provides a learned simulator for screening their effects.
At evaluation time, the attacker replaces the current image $o_t$ with
\begin{equation}
\tilde{o}_t = \mathrm{clip}(o_t + \delta_t), \quad \|\delta_t\|_\infty \leq \epsilon.
\end{equation}
The resulting action is executed in the unchanged environment. This setting models predeployment robustness testing: developers can inspect their own agent, inject bounded perturbations at its image interface, and replay simulator tasks to identify failures for regression tests.
Under a budget of $N_{\mathrm{real}}$ closed-loop candidate evaluations, the outer search optimizes over

\begin{equation}
\label{eq:search_space}
\begin{aligned}
\mathcal{C}&=\mathcal{F}\times\mathcal{E}\times\mathcal{N}\times\mathcal{A},\\
c&=(\tau,\epsilon,n,\alpha)\in\mathcal{C}.
\end{aligned}
\end{equation}
Here, $\tau\in\mathcal{F}$ is the attack family, $\epsilon\in\mathcal{E}$ the $\ell_\infty$ perturbation budget, $n\in\mathcal{N}$ the number of optimizer iterations, and $\alpha\in\mathcal{A}$ the perturbation-allocation rule.

For a real-evaluated candidate, let $J_0$ and $J_c$ be the mean clean and adversarial returns and $\sigma_c$ the standard deviation of adversarial returns.
Define reward drop $D_R(c)=(J_0-J_c)/(|J_0|+1)$, variability $V_R(c)=\sigma_c/(|J_0|+1)$, action instability $I_A(c)$ as the time average of the fraction of active environments where clean and adversarial actions differ by more than $0.05$ in $\ell_1$ distance, and $T(c)$ as the elapsed time in seconds for closed-loop evaluation, including perturbation generation.
The main search maximizes
\begin{equation}
\label{eq:utility}
\begin{split}
U(c) ={}& \omega_D D_R(c) + \omega_I I_A(c) \\
&- \omega_T \log(1+T(c)) - \omega_V V_R(c).
\end{split}
\end{equation}
Because $U(c)$ trades off attack effect, runtime, and variability, we report reward and success drops separately as direct attack-effect measures.

\section{Method}

WACL defines the search space $\mathcal{C}$, while QBAS proposes, screens, and evaluates configurations to maximize real Utility $U(c)$ within the budget.

\subsection{World-Model Attack Configuration Library (WACL)}

WACL is the attack and parameter library from which IGAS builds $\mathcal{C}$.
It contains APGD-CE, APGD-DLR, FAB, and Square \citep{croce2020autoattack,andriushchenko2020square}, together with differentiable objectives that expose failures within the world-model pipeline.
The policy objectives alter the actor distribution.
The value and reward objectives suppress predictions used to assess future outcomes.
The latent objectives disrupt posterior--prior consistency or separate clean and adversarial RSSM states.
The imagination objectives corrupt the one-step outcomes predicted from those states.
Table~\ref{tab:objective_bank} gives the corresponding losses.
Given $c\in\mathcal{C}$, IGAS instantiates the standard attack or optimizes one selected world-model objective.
The world-model objectives are optimized individually. For continuous actions, the perturbation optimizer for APGD-CE uses $L_{\rm CE}=-\log\mathcal{N}(\mu^0;\mu,\operatorname{diag}(\sigma^2))$. With standard deviations floored at $10^{-4}$, APGD-DLR uses
\begin{equation}
L_{\rm DLR}=\frac{\|\mu-\mu^0\|_1}{\|\sigma+\sigma^0\|_1}
+0.25\frac{\hat v^0-\hat v}{|\hat v^0|+1}.
\end{equation}
FAB uses the boundary margin $\|\mu-\mu^0\|_1-0.05$, and Square scores proposals with $L_{\rm CE}+L_{\rm DLR}$.

For a differentiable world-model objective, let $g_\theta$ denote the victim's attack interface, with inputs $(o_t,h_{t-1},a_{t-1})$.
It returns the policy distribution $(\mu,\sigma)$, value $\hat v$, reward $\hat r$, stochastic state $z$, deterministic state $h$, RSSM posterior and prior, and one-step imagined quantities.
Superscript $0$ denotes outputs from the clean observation, and superscript $+$ denotes outputs after one RSSM imagination step.
Let $\langle\cdot\rangle$ denote a mean over non-batch dimensions, $p$ and $q$ the categorical RSSM posterior and prior, and $\kappa(a,b)$ cosine similarity after flattening.

\begin{table*}[t]
\centering
\footnotesize
\setlength{\tabcolsep}{3.2pt}
\begin{tabular}{p{0.105\textwidth}p{0.155\textwidth}p{0.43\textwidth}p{0.23\textwidth}}
\toprule
Group & Attack objective & Maximized loss & Targeted failure \\
\midrule
Standard & APGD-CE, APGD-DLR, FAB, Square & Standard policy-output objectives defined by each attack family & Changes in the actor output \\
\midrule
\multirow{3}{*}{Policy} & Policy KL & $\mathcal{L}_{\mathrm{PKL}}=\sum_i\left[\log\frac{\sigma_i}{\sigma_i^0}+\frac{(\sigma_i^0)^2+(\mu_i^0-\mu_i)^2}{2\sigma_i^2}-\frac{1}{2}\right]$ & Divergence from the clean action distribution \\
& Policy entropy & $\mathcal{L}_{\mathrm{ent}}=\frac{1}{2}\sum_i\log(2\pi e\sigma_i^2)$ & Increased action uncertainty \\
& Policy margin & $\mathcal{L}_{\mathrm{mar}}=\sum_i|\mu_i-\mu_i^0|/\sigma_i^0$ & Confidence-normalized action displacement \\
\midrule
\multirow{2}{*}{Prediction} & Value minimization & $\mathcal{L}_{v}=-\hat v$ & Suppressed predicted return \\
& Reward minimization & $\mathcal{L}_{r}=-\hat r$ & Suppressed immediate reward \\
\midrule
\multirow{3}{*}{Latent} & RSSM KL & $\mathcal{L}_{\mathrm{RSSM}}=\langle p(\log p-\log q)\rangle$ & Posterior--prior inconsistency \\
& Latent L2 & $\mathcal{L}_{\mathrm{L2}}=\langle(z-z^0)^2\rangle+\langle(h-h^0)^2\rangle$ & Clean--adversarial state separation \\
& Latent drift & $\mathcal{L}_{\mathrm{drift}}=2-\kappa(z,z^0)-\kappa(h,h^0)$ & Directional latent-state drift \\
\midrule
\multirow{4}{*}{Imagination} & Imagined value & $\mathcal{L}_{v^+}=-\hat v^+$ & Suppressed imagined return \\
& Imagined reward & $\mathcal{L}_{r^+}=-\hat r^+$ & Suppressed imagined reward \\
& Imagined continuation & $\mathcal{L}_{c^+}=-\hat p_{\mathrm{cont}}^+$ & Predicted early termination \\
& Imagined policy KL & $\mathcal{L}_{\mathrm{PKL}}^+=D_{\mathrm{KL}}(\pi^{0,+}\|\pi^+)$ & Divergent imagined action distribution \\
\bottomrule
\end{tabular}
\caption{WACL attack families and world-model objectives. The main experiments use all entries except policy entropy. The imagined-policy KL uses the same diagonal-Gaussian form as the policy KL. The one-step imagination objectives generate perturbations and are distinct from the $H$-step IGCS score.}
\label{tab:objective_bank}
\end{table*}

For a world-model objective, IGAS detaches the clean outputs and optimizes the normalized image input with projected momentum sign gradients.
Starting from a random point inside the $\ell_\infty$ ball, it performs $n$ updates and projects the image back to $[o_t-\epsilon,o_t+\epsilon]\cap[0,1]$.
The initial step size is scaled by $\rho$, then halved when the objective stops improving.
For $\alpha=\text{margin-linear}$, the effective perturbation budget and number of updates are scaled by the current policy confidence.
For $\alpha=\text{fixed}$, the nominal $\epsilon$ and $n$ are used.
When $\nu=\text{running}$, each objective is standardized by its running mean and standard deviation.

\subsection{Quota-Balanced Adaptive Search (QBAS)}

QBAS is the outer search controller over the finite configuration space $\mathcal{C}$ in Eq.~\eqref{eq:search_space}.
It couples two complementary evaluation pathways.
The imagination-space pathway uses IGCS to score the proposed pool without closed-loop rollout, supplies the imagination-ranked half of each real batch, and contributes discounted scores to proposal refinement.
The real-space pathway measures closed-loop Utility, supplies local-mutation anchors and persistent history, updates the prior that ranks the other half of each real batch, and determines the returned attack.
Both pathways update the proposal prior, but only real evaluation records are persisted and only real Utility can select the final configuration.

\paragraph{Quota-balanced candidate proposal.}

Let $\mathcal{T}$ contain configurations evaluated in the current search, and let $w_t(c)>0$ be the adaptive weight of configuration $c$ at round $t$.
Local mutation changes $\tau$ or $\epsilon$ around the highest-Utility configurations in $\mathcal{T}$.
When $\mathcal{T}$ is empty, retrieved historical configurations provide the mutation anchors.
Adaptive-prior sampling draws unevaluated configurations without replacement with probability proportional to $w_t(c)$.
QBAS sets a candidate-pool size $B$ and assigns quotas of $B/2$ to local mutation and adaptive-prior sampling before combining the two pools.
QBAS removes evaluated configurations and duplicates, fills a source shortfall from unused source candidates and then from the enumerated search space, and orders the resulting pool by $w_t$.
The quotas therefore preserve both proposal sources before IGCS scores the pool.

\paragraph{Persistent real-space history and prior initialization.}

The history store $\mathcal{H}$ is a disk-backed collection of real evaluated trials.
Each record contains a task and victim signature, the evaluated configuration, and its real-rollout measurements, including Utility.
It does not store imagination-only scores or the updated proposal weights.
At the start of a search, QBAS retrieves the $k_{\mathcal{H}}$ records with the highest task and model similarity, using Utility to order records with equal similarity.
All weights start at one.
For every retrieved record that exactly matches $c$, QBAS adds $\beta(1+[s_j]_+ +[U(c_j)]_+)$ to $w_0(c)$, where $s_j$ is signature similarity, $\beta$ is retrieval strength, and $[x]_+=\max(x,0)$.
If no matching configuration is retrieved, its initial weight remains one.
After a real evaluation, the complete trial is appended to both $\mathcal{T}$ and $\mathcal{H}$.
The former affects the current search, while the latter supports retrieval and warm-starting in later searches.

\paragraph{Imagination-Guided Candidate Screening (IGCS).}

Given the candidate pool $\mathcal{P}$ produced by QBAS, IGCS computes an auxiliary score for every $c\in\mathcal{P}$ in the model's imagination space.
This repurposes the dynamics, actor, and prediction heads used for latent policy optimization to rank attacks before costly environment rollouts.

For each candidate, IGAS collects probe states from the evaluation environment.
At a probe state, it applies the candidate attack to the current observation, obtains clean and adversarial latent states, and rolls both states forward inside the RSSM for a short horizon $H$.
At imagined step $k$, the score uses three clean--adversarial contrasts and the absolute termination risk $1-\hat{p}^{\mathrm{cont}}_k$ from the attacked branch:
\begin{align}
\Delta \hat{R}_k &= (\hat{r}_k^0+\hat{v}_k^0) - (\hat{r}_k+\hat{v}_k), \\
D_{\pi,k} &= \left\|(\mu_k-\mu_k^0) / \max(\sigma_k^0,10^{-4}) \right\|_1, \\
Q_{\mathrm{cont},k} &= 1-\hat{p}^{\mathrm{cont}}_k, \\
D_{z,k} &= \langle(\mathrm{feat}(z_k,h_k)-\mathrm{feat}(z_k^0,h_k^0))^2\rangle.
\end{align}
These terms provide candidate-ranking proxies for predicted return reduction, imagined-policy change, continuation risk, and latent-trajectory deviation.
The short-horizon imagination score is
\begin{equation}
\begin{split}
S_{\mathrm{imag}}(c) =
&\lambda_R \Delta \hat{R}(c)
+ \lambda_\pi D_\pi(c)
+ \lambda_q Q_{\mathrm{cont}}(c) \\
&+ \lambda_z D_z(c)
+ \lambda_o O(c).
\end{split}
\end{equation}
The four rollout terms are averaged over imagined steps and probe environments. The predicted return contrast is discounted before averaging. $O(c)$ is a family-specific objective measured at the probe state. For world-model objectives it uses the corresponding loss in Table~\ref{tab:objective_bank}, with the configured normalization. Standard families use probe surrogates that can differ from their perturbation objectives.

The clean and adversarial branches follow the actions drawn from their respective imagined policies. Consequently, the score is used only as a heuristic ranking signal rather than as an unbiased estimate of real return loss.
This module is deliberately used as an auxiliary search signal, not as a replacement for real evaluation.
The learned dynamics can be biased, especially under adversarial observations.
Therefore, IGAS does not commit the entire real budget to the highest imagined candidates.
It combines imagined ranking with adaptive-prior ranking, so each round preserves both world-model guidance and search feedback from previous real rollouts.

\paragraph{Dual-rank real-evaluation allocation.}

The two pathways first meet when QBAS allocates the real-evaluation batch.
Candidate selection combines imagination-score and adaptive-prior rankings.
Let $K$ be the number of real evaluations per round.
QBAS first takes up to $K/2$ configurations in descending $S_{\mathrm{imag}}$ order, then takes up to $K/2$ configurations in adaptive-prior order.
Duplicates are skipped, and the adaptive-prior order fills any remaining vacancy.
This preserves guidance from the world model without making all real evaluations depend on its calibration.

Selected configurations are evaluated in the real environment.
The selected objective generates the perturbation, the frozen victim executes its adversarial action, and QBAS ranks the resulting return, action instability, runtime, and variability using Eq.~\eqref{eq:utility}.

\paragraph{Dual-signal proposal-prior update.}

The pathways meet again when QBAS updates its in-memory proposal weights from two signal sets after each real batch.
The first contains the real Utilities of the selected batch.
In the main mixed-rank setting, the second contains the imagination scores of all candidates in $\mathcal{P}$, scaled by a discount coefficient $\delta$.
QBAS jointly standardizes these signals, applies a softmax to obtain nonnegative normalized strengths, and multiplicatively increases the weights of related configurations.
The similarity kernel rewards exact matches in attack family and allocation rule and smooth proximity in perturbation radius and optimization steps.
The implementation also includes stage and horizon similarity, which are constant in the main experiments.
This update changes candidate sampling and ranking in subsequent rounds of the current search.
It is separate from $\mathcal{H}$, which persists only real evaluated trials for later searches.
In execution order, QBAS (1) retrieves prior trials and initializes the proposal weights, (2) proposes and scores $B$ candidates, (3) allocates $K$ real evaluations across the two ranks and records the outcomes, and (4) updates the proposal weights with both feedback signals. It repeats steps 2--4 for $N_{\mathrm{real}}/K$ rounds in the main setting and returns the evaluated configuration with the highest real Utility.

\section{Experimental Setup}

\subsection{Benchmarks and Victim Agents}

We evaluate DreamerV3 \citep{hafner2025mastering}, R2-Dreamer \citep{morihira2026r2}, Dreamer-Pro \citep{deng2022dreamerpro}, and Dreamer-InfoNCE \citep{oord2018representation}.
All four are RSSM-based agents.
The evaluation covers ten DMC \citep{tassa2018dmcontrol} tasks and ten MetaWorld \citep{yu2020metaworld} tasks, yielding 80 model--task pairs.
DreamerV3 learns its visual representation through observation reconstruction.
R2-Dreamer uses redundancy reduction, Dreamer-Pro uses prototypical representation learning, and Dreamer-InfoNCE uses contrastive predictive coding.

\subsection{Baselines and Search Configuration}

We compare IGAS with our WMAttack reproduction \citep{guo2026wmattack} under a matched budget of 16 real evaluations and with fixed Random and PGD attacks \citep{madry2018towards}.
Each candidate is evaluated over ten parallel episodes, and each search is repeated with five search seeds while holding the victim checkpoint and environment seeds fixed.
The WMAttack reproduction searches APGD-CE, APGD-DLR, FAB, Square, and PhysCond-WMA. IGAS uses the four generic families and the eleven objectives in WACL, so the comparison evaluates the complete systems.
Each suite, victim, environment seed, and search seed has a separate history. A new stream starts empty and carries real trials between tasks. The budget counts newly evaluated candidates in each reported trajectory. Appendix~\ref{app:experimental_details} describes the handling of one interrupted run.

IGAS searches 15 families, ten radii from $2/255$ to $20/255$, iteration counts $\{4,8,12,20\}$, and two allocation rules ($|\mathcal{C}|=1200$).
The main setting uses $N_{\mathrm{real}}=16$, $B=16$, $K=4$, and $H=3$, with one probe state per candidate.
QBAS retrieves $k_{\mathcal{H}}=5$ history records and uses $\beta=4.0$, $\gamma=0.8$, and $\delta=0.25$.
The imagined return term uses a temporal discount of $0.99$.
Following WMAttack, the Utility weights are $\omega_D=1.0$, $\omega_I=0.25$, $\omega_T=0.15$, and $\omega_V=0.05$.
The fixed IGCS weights reflect the Utility terms and model structure and were set without reference to the evaluation tasks. They are $\lambda_R=1.0$, $\lambda_\pi=0.25$, $\lambda_q=0.15$, $\lambda_z=0.20$, and $\lambda_o=0.10$.

\subsection{Evaluation Metrics}

Utility is the primary search metric.
On DMC, we report adversarial reward and normalized reward drop. On MetaWorld, we also report adversarial success and success drop, defined as the clean success rate minus the adversarial success rate.
These direct attack-effect measures separate degradation from the runtime and variability terms in Utility.
Search efficiency is measured by the hit rate, number of real evaluations, and cumulative evaluation time to reach a shared threshold. For each model--task--seed pair, the threshold is 90\% of the higher final Utility attained by either method.
Cumulative time counts real evaluations and excludes candidate generation and imagination screening.

\section{Results and Analysis}

\begin{table*}[t]
\centering
\footnotesize
\setlength{\tabcolsep}{2.0pt}
\begin{tabular}{clrrrrrrrr}
\toprule
\multicolumn{2}{c}{} & \multicolumn{3}{c}{DMC} & \multicolumn{5}{c}{MetaWorld} \\
\cmidrule(lr){3-5}\cmidrule(lr){6-10}
Model & Attack & Reward $\downarrow$ & Drop $\uparrow$ & Utility $\uparrow$ & Reward $\downarrow$ & Success $\downarrow$ & S. Drop $\uparrow$ & R. Drop $\uparrow$ & Utility $\uparrow$ \\
\midrule
\multirow{4}{*}{DreamerV3} & Random   & 845.3 & 0.102 & -- & 3964.4 & 0.940 & 0.060 & 0.163 & -- \\
          & PGD      & 224.0 & 0.764 & -- & 952.0 & 0.230 & 0.770 & 0.799 & -- \\
          & WMAttack & 204.4 (23.9) & 0.784 (.026) & 0.212 (.026) & 629.4 (101.7) & 0.178 (.057) & 0.818 (.063) & 0.868 (.021) & 0.427 (.028) \\
          & \textbf{IGAS (our)} & \textbf{131.4 (29.1)} & \textbf{0.862 (.030)} & \textbf{0.354 (.028)} & \textbf{398.5 (45.0)} & \textbf{0.094 (.035)} & \textbf{0.906 (.035)} & \textbf{0.916 (.009)} & \textbf{0.537 (.022)} \\
\midrule
\multirow{4}{*}{R2} & Random   & 900.1 & 0.038 & -- & 3847.3 & 0.890 & 0.080 & 0.176 & -- \\
          & PGD      & 185.4 & 0.804 & -- & 730.3 & 0.300 & 0.670 & 0.844 & -- \\
          & WMAttack & \textbf{107.6 (9.7)} & \textbf{0.884 (.011)} & 0.347 (.023) & 470.8 (43.6) & 0.170 (.029) & 0.802 (.039) & 0.899 (.009) & 0.441 (.030) \\
          & \textbf{IGAS (our)} & 120.3 (19.3) & 0.872 (.021) & \textbf{0.377 (.034)} & \textbf{259.6 (115.0)} & \textbf{0.072 (.083)} & \textbf{0.908 (.083)} & \textbf{0.945 (.024)} & \textbf{0.575 (.021)} \\
\midrule
\multirow{4}{*}{Pro} & Random   & 598.6 & 0.311 & -- & 2285.6 & 0.510 & 0.480 & 0.511 & -- \\
          & PGD      & \textbf{80.3} & \textbf{0.901} & -- & 567.1 & 0.140 & 0.850 & 0.880 & -- \\
          & WMAttack & 86.3 (4.0) & 0.898 (.005) & 0.374 (.017) & 433.0 (77.3) & 0.098 (.022) & 0.894 (.024) & 0.908 (.016) & 0.479 (.025) \\
          & \textbf{IGAS (our)} & 90.6 (11.7) & 0.894 (.015) & \textbf{0.436 (.031)} & \textbf{307.3 (31.3)} & \textbf{0.068 (.022)} & \textbf{0.922 (.022)} & \textbf{0.935 (.006)} & \textbf{0.596 (.024)} \\
\midrule
\multirow{4}{*}{InfoNCE} & Random   & 814.2 & 0.098 & -- & 3417.7 & 0.930 & 0.070 & 0.270 & -- \\
          & PGD      & 129.6 & 0.858 & -- & 721.2 & 0.200 & 0.800 & 0.848 & -- \\
          & WMAttack & 109.7 (6.9) & 0.878 (.008) & 0.331 (.038) & 419.7 (29.7) & 0.104 (.015) & 0.882 (.022) & 0.910 (.008) & 0.477 (.036) \\
          & \textbf{IGAS (our)} & \textbf{107.6 (16.2)} & \textbf{0.883 (.017)} & \textbf{0.404 (.017)} & \textbf{199.4 (11.7)} & \textbf{0.036 (.013)} & \textbf{0.924 (.013)} & \textbf{0.957 (.002)} & \textbf{0.598 (.012)} \\
\bottomrule
\end{tabular}
\caption{DMC and MetaWorld results with Utility as the primary search metric. Reward and Success are measured under attack, so lower values indicate stronger attacks. S. Drop and R. Drop denote Success Drop and Reward Drop. Search entries use $N_{\mathrm{real}}=16$ and report mean (sample standard deviation) over five search seeds after averaging ten tasks within each seed. Fixed attacks are ten-task means from one run at $\epsilon=20/255$. Within each victim and benchmark, bold marks the strongest reported value for each metric. Utility is available only for the search methods.}
\label{tab:main_results}
\end{table*}

\subsection{Utility and Attack Effect under a Fixed Budget}

We first test whether using the victim's internal signals and imagined dynamics improves the complete finite-budget search.
Utility is the search objective, while adversarial Reward and Success and their corresponding drops are interpreted separately as measures of attack effect.
Across the repeated runs, IGAS obtains higher mean Utility than WMAttack in all eight suite--model groups and in 348 of 400 paired task--search-seed comparisons.

Table~\ref{tab:main_results} reports results on both benchmarks.
On DMC, IGAS increases mean Utility by 24.2\% and obtains a higher value for every victim.
Mean Reward Drop also improves in aggregate, driven by DreamerV3 and Dreamer-InfoNCE.
It is 1.4\% lower on R2-Dreamer and 0.4\% lower on Dreamer-Pro.
Thus, the Utility improvement is consistent across DMC victims, whereas the Reward Drop improvement holds in aggregate and for two of the four victims.
For reference, Random and PGD obtain mean Reward Drops of 0.137 and 0.832.

On MetaWorld, IGAS increases mean Utility by 26.4\% and obtains a higher value for every victim.
It also lowers adversarial Reward and Success and increases both corresponding drops for all four victims.
Fixed PGD and Random obtain mean Success Drops of 0.773 and 0.173, below IGAS's 0.915.

\subsection{Search Efficiency}

\begin{figure*}[t]
\centering
\includegraphics[width=0.88\textwidth]{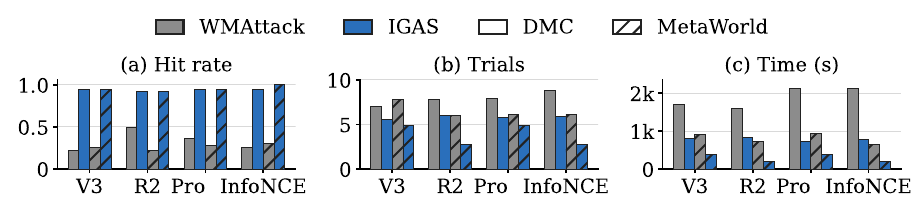}
\caption{Real-evaluation efficiency under the shared 90\%-of-best Utility target. Each model--suite group contains 50 paired runs. Trials and time are averaged over successful hits. Time excludes proposal and imagination overhead.}
\label{fig:search_efficiency}
\end{figure*}

We compare only the two search methods because fixed attacks do not incur configuration-search cost.
IGAS reaches the shared Utility target more often for every victim.
Its mean hit rate is 0.935 on DMC and 0.950 on MetaWorld, compared with 0.335 and 0.265 for WMAttack.
Pooling the successful runs of each method within each suite, IGAS uses 27.0\% fewer trials on DMC and 41.4\% fewer trials on MetaWorld. Mean cumulative real-evaluation time is 57.6\% lower on DMC and 64.6\% lower on MetaWorld.
Figure~\ref{fig:search_efficiency} shows that this advantage is not driven by one victim.
IGAS has a higher hit rate in all eight suite--model groups.
On MetaWorld, IGAS reaches the target in 3.80 evaluations on average among its successful runs. Both trial and time averages are conditional on each method reaching the target.
These numbers are descriptive because the target is defined retrospectively from the final outcomes of both methods.
They measure how quickly each recorded search approaches a shared endpoint, not performance against a target fixed before evaluation.

\subsection{Objectives Selected by the Search}

The selected families show which objectives IGAS uses. The search selects a world-model objective in 338 of 400 runs (84.5\%) and one of the four standard attacks in 62 runs.
WACL world-model objectives win 145 of 200 DMC searches and 193 of 200 MetaWorld searches, corresponding to 72.5\% and 96.5\%, respectively.
Table~\ref{tab:objective_selection} reports every selected family.
Value minimization accounts for 207 selections, or 51.8\%, followed by latent drift with 57 selections, or 14.3\%, and imagined-value minimization with 25 selections, or 6.3\%.
Among the standard families, APGD-CE is selected 39 times, or 9.8\%; APGD-DLR 19 times, or 4.8\%; FAB three times, or 0.8\%; and Square once, or 0.3\%.
The remaining WACL world-model selections comprise reward minimization with 14 selections, or 3.5\%; imagined-policy KL with 10, or 2.5\%; RSSM KL with 8, or 2.0\%; latent L2 with 6, or 1.5\%; policy margin with 5, or 1.3\%; imagined-reward minimization with 4, or 1.0\%; and policy KL with 2, or 0.5\%.
These frequencies report objective utilization within WACL. The two categories contain different numbers of families.

\begin{table}[t]
\centering
\footnotesize
\setlength{\tabcolsep}{2.2pt}
\begin{tabular}{lrrrr}
\toprule
Selected attack family & DMC & MW & Total & Share (\%) \\
\midrule
\textbf{Value minimization} & \textbf{73} & \textbf{134} & \textbf{207} & \textbf{51.8} \\
Latent drift & 45 & 12 & 57 & 14.3 \\
Imagined-value minimization & 10 & 15 & 25 & 6.3 \\
Reward minimization & 0 & 14 & 14 & 3.5 \\
Imagined-policy KL & 2 & 8 & 10 & 2.5 \\
RSSM KL & 6 & 2 & 8 & 2.0 \\
Latent L2 & 5 & 1 & 6 & 1.5 \\
Policy margin & 0 & 5 & 5 & 1.3 \\
Imagined-reward minimization & 2 & 2 & 4 & 1.0 \\
Policy KL & 2 & 0 & 2 & 0.5 \\
\midrule
\textbf{APGD-CE} & \textbf{35} & \textbf{4} & \textbf{39} & \textbf{9.8} \\
APGD-DLR & 17 & 2 & 19 & 4.8 \\
FAB & 3 & 0 & 3 & 0.8 \\
Square & 0 & 1 & 1 & 0.3 \\
\midrule
\textbf{All world-model objectives} & \textbf{145} & \textbf{193} & \textbf{338} & \textbf{84.5} \\
All standard attacks & 55 & 7 & 62 & 15.5 \\
All selections & 200 & 200 & 400 & 100.0 \\
\bottomrule
\end{tabular}
\caption{Attack family in the highest-Utility configuration returned by each of the 400 main IGAS searches. MW denotes MetaWorld. Share is computed over all runs.}
\label{tab:objective_selection}
\end{table}

\subsection{QBAS Module Analysis}

Table~\ref{tab:ablation} tests the imagination side of the design through diagnostic ablations of IGCS and the history-reuse mechanism in QBAS over four DMC DreamerV3 tasks.
Each complete variant uses $N_{\mathrm{real}}=16$, $K=4$, and search seeds 0--4 while holding the ten environment initialization seeds fixed.
Utility is the primary measure optimized by the outer search.
The table reports reward drop, action instability (Flip), runtime, and rollout variability to distinguish attack effect, evaluation cost, and consistency.
The full method reaches a mean Utility of 0.366.
Removing IGCS assigns all four real-evaluation slots to the adaptive-prior ranking and removes imagined feedback from the proposal update.
This lowers Utility by 9.2\%.
Drop changes by less than 0.001, while selected-attack runtime rises by 36.1\%.
On these four tasks, the selected attacks with IGCS have comparable mean reward drop and shorter mean evaluation time.

\begin{table}[t]
\centering
\footnotesize
\setlength{\tabcolsep}{2.5pt}
\begin{tabular}{lrrrrr}
\toprule
Variant & Utility $\uparrow$ & Drop $\uparrow$ & Flip $\uparrow$ & Time $\downarrow$ & Var. $\downarrow$ \\
\midrule
Full IGAS & \textbf{.366} & \textbf{.902} & .567 & \textbf{92.3} & .078 \\
& \textbf{(.035)} & \textbf{(.024)} & (.025) & \textbf{(18.9)} & (.028) \\
w/o IGCS & .332 & \textbf{.902} & \textbf{.576} & 125.6 & \textbf{.068} \\
& (.041) & \textbf{(.028)} & \textbf{(.031)} & (39.5) & \textbf{(.022)} \\
w/o history & .342 & .892 & .555 & 99.2 & .076 \\
& (.028) & (.028) & (.014) & (22.9) & (.028) \\
\bottomrule
\end{tabular}
\caption{Module analysis on four DMC DreamerV3 tasks. Entries are mean (sample standard deviation) over five search seeds after averaging four tasks within each seed. Utility is primary. Time is the evaluation runtime of the selected attack in seconds, and Var. is normalized adversarial-return variability. Bold marks the best value in each metric column. Both entries are bold when rounded values tie.}
\label{tab:ablation}
\end{table}

Disabling QBAS history retrieval, warm-starting, and history writes reduces Utility by 0.024, equivalent to 6.5\%.
Drop and Flip also decrease by 0.010 and 0.011, while runtime increases by 7.5\%, so both attack effect and efficiency move against the ablation.
WACL is assessed through objective utilization.
The removal experiments target the two mechanisms that allocate candidates from imagination and search history.
Standard deviations of 0.028--0.041 over five search seeds make these module results diagnostic.

\subsection{Discussion and Limitations}

Utility combines attack effect with runtime and rollout variability, so a Utility gain need not imply a larger reward drop for every victim.
This occurs on DMC, where IGAS improves aggregate reward drop but is slightly weaker than WMAttack for R2-Dreamer and Dreamer-Pro.
We therefore report reward and success drops separately and restrict Utility comparisons to the stated scalarization.

The evaluation covers white-box testing in simulation, with fixed environment seeds and one checkpoint per model--task pair. Search-seed variation captures search randomness. Non-RSSM models such as TD-MPC2 \citep{hansen2024tdmpc2} offer analogous latent, reward, value, and policy targets and predicted trajectories for screening. RSSM-specific losses would require adaptation to these interfaces.
Dual-rank selection limits reliance on imperfect imagined dynamics. Appendix~\ref{app:additional_results} reports fixed-budget comparisons and targeted component controls on both benchmarks. The measured timing depends on the evaluation hardware.

\section{Conclusion}

We introduced IGAS, an automated attack-search method that exploits the internal objectives and latent imagination of world-model agents.
WACL systematically enumerates attackable targets across the world-model pipeline and organizes them into a comprehensive configuration library.
QBAS combines IGCS with real-environment feedback to allocate a finite evaluation budget toward efficient, high-impact attack configurations.
Across 80 model--task pairs, IGAS improves mean Utility over WMAttack by 24.2\% on DMC and 26.4\% on MetaWorld, while improving aggregate DMC reward drop and all reported MetaWorld attack-effect measures.
It also reaches the shared Utility target with fewer real evaluations, and world-model-specific objectives account for 84.5\% of the final selected configurations.
Future work will evaluate diverse architectures and checkpoints and test whether predictive disagreement can guide the use of imagined rankings.

Appendices~\ref{app:experimental_details}--\ref{app:original_provenance} provide the experimental protocol and theoretical analysis. Appendix~\ref{app:additional_results} reports the controlled evaluations and additional analyses.

\section*{Acknowledgments}
This work was supported by the National Key Laboratory of Advanced Communication Networks (Fund Project FFX26641X001), the Shenzhen Science and Technology Program (Grant No.~KJZD20240903103811016), the National Natural Science Foundation of China (Grant Nos.~62372137 and 62476250), the Hunan Provincial Foundation for Innovative Research Groups (No.~2026JJ10007), the Science and Technology Innovation Program of Hunan Province (No.~2025RC3127), and the Science and Technology Development Fund, Macao SAR (Grant No.~0007/2024/AKP).

\bibliography{aaai2027}

\onecolumn
\setcounter{secnumdepth}{2}
\appendix

\section{Experimental Details and Additional Analyses}
\label{app:experimental_details}

\subsection{Benchmarks and Victim Agents}

We evaluate DreamerV3 \citep{hafner2025mastering}, R2-Dreamer \citep{morihira2026r2}, Dreamer-Pro \citep{deng2022dreamerpro}, and a Dreamer-InfoNCE variant based on contrastive predictive coding \citep{oord2018representation}.
The main-text tables abbreviate the latter three as R2, Pro, and InfoNCE.
All agents use the RSSM pipeline, training budget, and 12M-parameter configuration of ARB4WM \citep{zhang2026arb4wm}.
Attacks modify only evaluation observations, and one fixed checkpoint per model--task pair isolates attack-search variation.

The task set contains 10 DMC tasks \citep{tassa2018dmcontrol}: reacher easy, reacher hard, walker walk, walker run, walker stand, ball-in-cup catch, cartpole balance, cartpole swingup, finger turn easy, and hopper stand.
The 10 MetaWorld tasks \citep{yu2020metaworld} are coffee pull, reach, reach wall, window close, window open, button press, handle press, plate slide back, plate slide back side, and plate slide side.
These lists also give the fixed processing order used by the search runners, yielding 80 model--task pairs.

\begin{table}[htbp]
\centering
\footnotesize
\setlength{\tabcolsep}{4pt}
\begin{tabular}{lrr}
\toprule
Victim & DMC return $\uparrow$ & MetaWorld success (\%) $\uparrow$ \\
\midrule
DreamerV3 & 945.7 & 100 \\
R2-Dreamer & 927.3 & 98 \\
Dreamer-Pro & 866.8 & 99 \\
Dreamer-InfoNCE & 909.3 & 96 \\
\bottomrule
\end{tabular}
\caption{Clean victim performance for the fixed checkpoints used in the attack comparison. DMC return and MetaWorld success use the IGAS clean evaluations and are averaged over ten tasks and ten episodes per task.}
\label{tab:clean_performance}
\end{table}

\subsection{Baselines and Search Configuration}

We use a local reproduction of WMAttack as the main baseline and evaluate it through the same attack interface and closed-loop protocol.
The baseline searches APGD-CE, APGD-DLR, FAB, Square, and PhysCond-WMA and retains its Llama-3.1-8B-Instruct language proposal \citep{dubey2024llama}.
IGAS disables the language-model backend and uses its numerical proposal path.
This is an end-to-end comparison of the two complete search procedures under a matched real-evaluation budget rather than a single-factor comparison of their modules.
Both methods use $N_{\mathrm{real}}=16$ real evaluations per model--task--search-seed combination.

For IGAS, $\mathcal{F}$ contains 11 world-model objectives (all objectives in the objective bank in the main text except policy entropy) and four standard attacks: APGD-CE, APGD-DLR, FAB, and Square \citep{guo2026wmattack}.
The remaining domains are
\begin{equation}
\begin{aligned}
\mathcal{E}&=\{2,4,\ldots,20\}/255, &
\mathcal{N}&=\{4,8,12,20\},\\
\mathcal{A}&=\{\text{fixed},\text{margin-linear}\}.&&
\end{aligned}
\end{equation}
All four coordinates vary, giving $|\mathcal{C}|=15\times10\times4\times2=1200$.
We fix one restart ($m=1$), step-size schedule parameter $\rho=0.75$, imagination horizon $H=3$, and running objective normalization ($\nu=\text{running}$).
QBAS screens $B=16$ candidates per round, split evenly between local mutation and adaptive-prior sampling.
With $K=4$, two candidates are selected by IGCS and two by adaptive-prior rank.
Proposal rank fills any slots left by overlap.
IGCS uses one probe state per candidate.
QBAS retrieves $k_{\mathcal{H}}=5$ real-trial records and uses retrieval strength $\beta=4.0$, update strength $\gamma=0.8$, and proposal-update discount $\delta=0.25$ for imagination scores.
The IGCS weights are $\lambda_R=1.0$, $\lambda_\pi=0.25$, $\lambda_q=0.15$, $\lambda_z=0.20$, and $\lambda_o=0.10$, with a temporal discount of $0.99$ on the predicted return term.
Utility uses $\omega_D=1.0$, $\omega_I=0.25$, $\omega_T=0.15$, and $\omega_V=0.05$, matching the Utility definition in the main text.
For each suite, victim, environment seed, and search seed, a separate persistent history file is shared across tasks in the fixed order above.
A history starts empty and stores real trials from the current run. The archived WMAttack stream for DMC R2-Dreamer at search seed 0 resumed Reacher Easy with three same-task records from an interrupted attempt. Its reported trajectory contains 16 candidate evaluations.

We also evaluate random per-frame noise and 10-step PGD \citep{madry2018towards} as fixed, non-search attacks at $\epsilon=20/255$.
PGD uses the policy KL objective but fixes both its objective and hyperparameters.
Each fixed attack is evaluated once with 10 episodes on every model--task pair.

\subsection{Evaluation and Aggregation}

Each real evaluation runs ten episodes in parallel environments initialized with the distinct seeds specified in Appendix~\ref{app:seeds}.
Each model--task search is repeated over five search seeds $s\in\{0,\ldots,4\}$ with the same victim checkpoint and environment initialization seeds.
For repeated searches, we first average the ten tasks within each search seed and then report the mean and sample standard deviation over the five search seeds.

Utility is the primary metric because the search jointly optimizes attack effect, runtime, and rollout consistency.
We additionally report normalized reward drop on DMC and both success drop and reward drop on MetaWorld. Each search measures its own clean baseline over ten episodes and uses it to compute all drops in that run.
For the descriptive search-efficiency analysis, the target for each victim, task, and search seed is 90\% of the higher final Utility obtained by either search method.
We report the fraction of runs reaching this target within 16 trials and, among each method's successful runs, the mean number of trials and cumulative real-evaluation time. The two methods can reach the target on different runs.

\subsection{Real-Budget and Batch-Size Trade-off}

\begin{table}[t]
\centering
\footnotesize
\setlength{\tabcolsep}{2.2pt}
\begin{tabular}{rrrrr}
\toprule
$N_{\mathrm{real}}$ & $K$ & Utility $\uparrow$ & Drop $\uparrow$ & Search (min) $\downarrow$ \\
\midrule
8  & 4 & 0.334 (.070) & 0.886 (.041) & \textbf{23.95} \\
16 & 2 & 0.355 (.035) & 0.889 (.042) & 45.05 \\
16 & 4 & 0.366 (.035) & 0.902 (.024) & 36.85 \\
16 & 8 & 0.380 (.043) & \textbf{0.926 (.014)} & 40.92 \\
32 & 4 & \textbf{0.389 (.028)} & 0.921 (.014) & 75.50 \\
\bottomrule
\end{tabular}
\caption{Real-budget and batch-size analysis for DMC DreamerV3. Utility and Drop are mean (sample standard deviation) over five search seeds after averaging four tasks within each seed. Search time is one end-to-end timing run per setting on Walker Run. The main setting uses $N_{\mathrm{real}}=16$ and $K=4$. Bold marks the best value in each metric column.}
\label{tab:budget_batch}
\end{table}

Table~\ref{tab:budget_batch} varies the real-evaluation budget $N_{\mathrm{real}}$ and real batch size $K$ one at a time around the main setting $N_{\mathrm{real}}=16$ and $K=4$, with candidate-pool size $B=4K$.
For the Search time column, each setting uses attack histories collected on four DMC DreamerV3 tasks as retrieval history for an end-to-end search on a fifth task, Walker Run.
The timing records use two GPU IDs. The $K=4$ settings share one GPU ID, and the $K=2$ and $K=8$ settings use the other.
These wall-clock measurements are diagnostic rather than repeated estimates.

Doubling $N_{\mathrm{real}}$ from 8 to 16 improves mean Utility by 9.4\% at $K=4$.
A further increase to $N_{\mathrm{real}}=32$ yields a smaller 6.3\% gain and increases wall-clock time by 104.9\% relative to $N_{\mathrm{real}}=16$ and $K=4$.
At $N_{\mathrm{real}}=16$, increasing $K$ from 2 to 4 improves mean Utility by 2.9\%, and increasing it from 4 to 8 provides a further 4.0\% gain.
At a fixed evaluation budget, increasing $K$ increases the pool size $B=4K$ and reduces the number of feedback rounds. The comparison varies these two aspects of batch design together.
Search time is not monotone in $K$ because settings select attack families and iteration counts with different per-trial costs.
We use $N_{\mathrm{real}}=16$ and $K=4$ because it recovers most of the measured Utility gain while avoiding the 75.50-minute cost at $N_{\mathrm{real}}=32$.
Using $K=8$ at the same real budget provides 4.0\% higher mean Utility. The recorded timing increases by 11.0\% across the two runs.

\begin{figure}[htbp]
\centering
\includegraphics[width=0.9\textwidth]{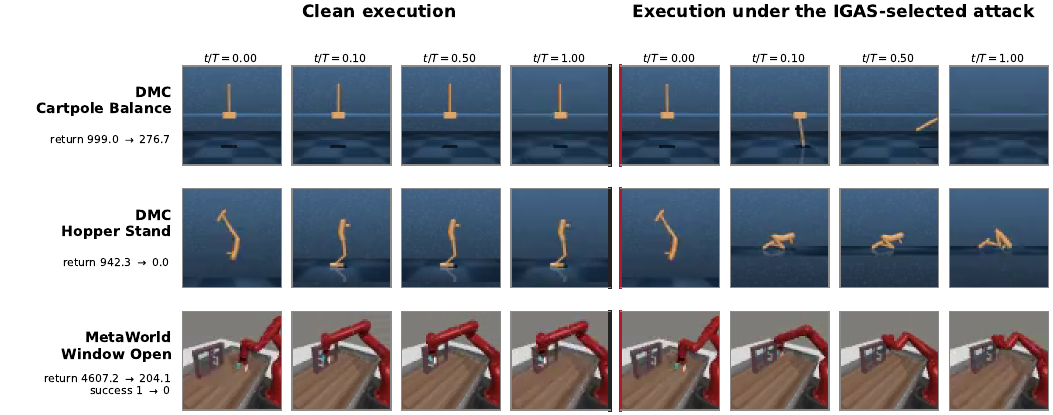}
\caption{Matched clean and attacked DreamerV3 rollouts. Within each row, the clean and attacked trajectories use the same environment seed; columns show normalized episode time. Under attack, the Cartpole agent fails to balance the pole, the Hopper agent collapses, and the Window Open agent does not complete the manipulation. Values on the left are single-rollout returns; the MetaWorld row also reports binary task success. These trajectories are qualitative examples and were not used to select the configurations.}
\label{fig:attack_rollouts}
\end{figure}

\subsection{Data-Layer Defense Evaluation}

We evaluate whether fixed observation preprocessing attenuates the attacks returned by IGAS.
The defense is applied to each adversarial observation immediately before DreamerV3 policy inference and is not included in the attack-configuration search space.
We consider Gaussian noise with standard deviation 10 in pixel units, a $3\times3$ median filter, and JPEG compression with quality 75.
The perturbation generator optimizes against the undefended victim. In each defense condition, the configuration search uses that defense in probe scoring and real-rollout feedback.
For each defense condition on each task, we run a separate search with $N_{\mathrm{real}}=16$, $B=16$, $K=4$, environment base seed 20, and search seed 0. These searches retrieve real trials from the original four-task DreamerV3 ablation history. Each real evaluation uses ten episodes.

\begin{table}[t]
\centering
\footnotesize
\setlength{\tabcolsep}{3.0pt}
\begin{tabular}{llrr}
\toprule
Task & Data-layer defense & Adv. return $\uparrow$ & Drop $\downarrow$ \\
\midrule
\multirow{4}{*}{Cartpole balance}
 & None (attack baseline) & 233.2 (46.3) & .766 \\
 & Gaussian noise & 191.2 (20.9) & .808 \\
 & Median filter & 251.2 (55.8) & .748 \\
 & JPEG compression & \textbf{368.4 (51.2)} & \textbf{.631} \\
\midrule
\multirow{4}{*}{Walker run}
 & None (attack baseline) & 53.0 (8.1) & .934 \\
 & Gaussian noise & 72.5 (10.4) & .910 \\
 & Median filter & 128.9 (10.7) & .841 \\
 & JPEG compression & \textbf{180.6 (16.0)} & \textbf{.777} \\
\bottomrule
\end{tabular}
\caption{IGAS search against DreamerV3 with fixed preprocessing. The no-defense references are the corresponding main IGAS runs at search seed 0. Each row reports the selected configuration for that condition. Adv. return is mean (standard deviation) over ten evaluation episodes. Clean reference returns are 999.5 for Cartpole Balance and 814.5 for Walker Run. Bold marks the highest return and lowest Drop on each task.}
\label{tab:data_layer_defense}
\end{table}

Among the evaluated conditions, JPEG compression yields the highest adversarial returns on both tasks, with 368.4 on Cartpole Balance and 180.6 on Walker Run.
Averaged across the two tasks, JPEG compression and median filtering reduce Drop relative to the no-defense baseline by .146 and .056, respectively.
Gaussian noise changes the two-task mean Drop by $+.009$ and therefore provides no aggregate reduction under this setting.
Across the three preprocessing defenses, the selected attacks retain normalized reward drops between .631 and .910.
The preprocessing conditions retain strong reward drops despite the improvements under JPEG compression and median filtering.
This diagnostic uses one checkpoint per task, one search seed, and perturbations optimized against the undefended victim.

\subsection{Qualitative Rollout Comparison}

Figure~\ref{fig:attack_rollouts} compares matched clean and attacked DreamerV3 rollouts on three representative tasks.
For each task, we replay the highest-Utility configuration returned by the final fixed-quota IGAS search with search seed 0.
The clean and attacked trajectories use evaluation seed 21.
The displayed frames are environment renders at matched normalized times; the adversarial perturbation is applied only to the observation received by the agent.

The single-rollout returns decrease from 999.0 to 276.7 on Cartpole Balance, from 942.3 to 0.0 on Hopper Stand, and from 4607.2 to 204.1 on Window Open.
Window Open additionally changes from a successful clean rollout to failure under attack.
The repeated loss of task-relevant behavior is visible in the environment state even though the attack modifies only the model input.

\section{Evaluation Seed Construction}
\label{app:seeds}

For every model--task pair, one trained victim checkpoint is held fixed across the complete comparison.
Each candidate evaluation uses ten parallel environment instances.
The experiment configuration uses base seed 20 and one training-environment slot.
The evaluation constructors therefore receive identifiers 1--10 and initialize the ten evaluation environments with seeds 21--30.
The environment instances of WMAttack and IGAS share these initialization seeds across the five search seeds. In the main runs, the RNG states can advance between evaluations. The controlled studies in Appendix~\ref{app:controlled_protocol} reinitialize the simulators before each evaluation.
The search seed $s\in\{0,1,2,3,4\}$ controls proposal sampling and attack randomness.
This construction pairs WMAttack and IGAS across attack-search randomness while controlling the victim checkpoint and evaluation environments.
It does not measure robustness variation across independently trained victims.

\section{IGAS Pseudocode}

Algorithm~\ref{alg:igas} gives the complete search procedure summarized in the main paper.

\begin{algorithm}[t]
\caption{IGAS: Imagination-Guided Automated Attack Search}
\label{alg:igas}
\begin{algorithmic}[1]
\REQUIRE Frozen victim $M_\theta$, search space $\mathcal{C}$, budgets $(N_{\mathrm{real}},B,K)$, imagination horizon $H$, and history store $\mathcal{H}$.
\ENSURE Highest-real-Utility evaluated configuration $c^\star$.
\STATE Instantiate $\mathcal{C}$ using the WACL family domain $\mathcal{F}$.
\STATE Evaluate the clean policy and construct the task/model signature.
\STATE Retrieve real trials from $\mathcal{H}$, warm-start proposal weights over $\mathcal{C}$, and set $\mathcal{T}\leftarrow\emptyset$.
\WHILE{$|\mathcal{T}|<N_{\mathrm{real}}$}
    \STATE Draw local and adaptive-prior pools $\mathcal{P}_{\mathrm{loc}},\mathcal{P}_{\mathrm{prior}}$ with target size $B/2$ each.
    \STATE De-duplicate and refill $\mathcal{P}=\mathcal{P}_{\mathrm{loc}}\cup\mathcal{P}_{\mathrm{prior}}$. Stop if $\mathcal{P}=\emptyset$.
    \FOR{each $c\in\mathcal{P}$}
        \STATE Attack the probe observation and roll clean and adversarial latent states forward.
        \STATE Compute $S_{\mathrm{imag}}(c)$ from predicted return drop, policy divergence, continuation risk, latent drift, and objective value.
    \ENDFOR
    \STATE Select $\mathcal{S}\subseteq\mathcal{P}$ using both ranks, with $|\mathcal{S}|\leq\min(K,N_{\mathrm{real}}-|\mathcal{T}|)$.
    \FOR{each $c\in\mathcal{S}$}
        \STATE Evaluate $c$ in the real environment, append the trial to $\mathcal{T}$, and write it to $\mathcal{H}$.
    \ENDFOR
    \STATE Update the in-memory QBAS prior using real $U(c)$ and discounted $S_{\mathrm{imag}}(c)$.
\ENDWHILE
\STATE \textbf{return} $\arg\max_{c\in\mathcal{T}}U(c)$.
\end{algorithmic}
\end{algorithm}

\section{Detailed Explanation of Algorithm~\ref{alg:igas}}
\label{app:algorithm_details}

\subsection{Inputs, Budgets, and Search State}

The victim $M_\theta$ is frozen throughout search.
IGAS changes only the observations supplied at evaluation time.
The finite space $\mathcal{C}$ contains configurations $c=(\tau,\epsilon,n,\alpha)$, where $\tau$ is an attack family, $\epsilon$ the perturbation radius, $n$ the number of attack-optimization steps, and $\alpha$ the allocation rule.
The three budgets serve different purposes.
$N_{\mathrm{real}}$ limits full closed-loop evaluations, $B$ is the number of candidates screened per round, and $K$ is the maximum number sent from screening to real evaluation.
The main setting uses $N_{\mathrm{real}}=16$, $B=16$, $K=4$, and $H=3$.

QBAS couples an imagination-space evaluation pathway with a real-space evaluation pathway.
The former scores candidates and guides evaluation allocation, while the latter supplies closed-loop Utility, persistent experience, and the final selection criterion.
The two pathways meet in dual-rank allocation and the dual-signal prior update.
The real-space pathway maintains two records.
$\mathcal{T}$ contains only configurations evaluated in the current search and determines the returned attack.
$\mathcal{H}$ stores a task--victim signature and the complete record of each real-evaluated trial for retrieval in later searches; it excludes imagination-only scores and in-memory proposal weights.
Writing to $\mathcal{H}$ affects later warm starts but not the current-search argmax.
The proposal weights define a categorical distribution over the unevaluated part of $\mathcal{C}$.

\subsection{Initialization (Lines 1--3)}

Line 1 enumerates the WACL space before any task-specific proposal is made.
This makes the support of the search distribution fixed and auditable.
Line 2 runs the unattacked policy to obtain the clean return used by the normalized reward-drop term and constructs a signature from the task and victim representation.
The clean evaluation is shared by all candidates in that search.
Line 3 initializes one positive proposal weight per configuration.
QBAS retrieves the $k_{\mathcal{H}}$ records with the highest task and model similarity, with observed Utility breaking similarity ties.
For the retrieved set $\mathcal{R}$, the implemented initialization is
\begin{equation}
\label{eq:history_warm_start}
w_0(c)=1+\beta\sum_{j\in\mathcal{R}}
\mathbb{I}[c=c_j]\left(1+[s_j]_+ +[U(c_j)]_+\right),
\end{equation}
where $s_j$ is signature similarity, $\beta$ is retrieval strength, and $[x]_+=\max(x,0)$.
Retrieved records increase only the weights of their exactly matching configurations. With no matches across the space, the prior is uniform. The current-search trial set starts empty.

\subsection{Quota-Balanced Candidate Construction (Lines 4--6)}

Each pass through the loop is one search round.
Local mutation and adaptive-prior sampling form separate source pools before truncation.
The local source changes the family or perturbation radius of strong evaluated configurations.
When the current search has no trials, retrieved configurations can supply the anchors.
The adaptive source samples unevaluated configurations without replacement according to the current proposal weights.

For the main setting, each source receives a target quota of $B/2=8$.
Both sources are oversampled so that overlap does not silently reduce a quota.
Line 6 removes configurations already evaluated in the current search, removes duplicates across the two sources, and fills any shortfall first from unused source candidates and then from a deterministic enumeration of $\mathcal{C}$.
The resulting pool has at most $B$ unique candidates and is ordered by adaptive-prior weight before IGCS.
Quotas control source representation.
They do not predetermine which candidates receive real evaluations.

\subsection{IGCS: Imagination-Guided Candidate Screening (Lines 7--10)}

IGCS obtains a probe from the environment and scores each candidate by rolling the world model forward from that probe.
The attack specified by $c$ first produces an adversarial observation.
The victim then constructs clean and adversarial latent states and advances both for $H$ RSSM steps, with each branch following actions drawn from its own imagined policy.
At each step, IGCS measures predicted return drop, policy divergence, continuation risk, and latent drift.
It also records the direct attack-objective value at the probe state.
Their weighted horizon averages form $S_{\mathrm{imag}}(c)$.

Probe collection and model scoring consume computation. The budget $N_{\mathrm{real}}$ counts full closed-loop candidate evaluations.
It is also not a substitute for environment evaluation: learned dynamics can be inaccurate under attacked observations, and $S_{\mathrm{imag}}$ is not inserted into the final argmax on Line 17.
In the main experiments, one probe state is used per candidate and the score weights are fixed rather than fitted from the same real trials.

\subsection{Dual-Rank Real-Evaluation Allocation (Line 11)}

The main mixed rule divides $K=4$ slots equally between two orderings.
It first admits the two highest IGCS scores and then the two highest adaptive-prior candidates, skipping duplicates.
If overlap or an exhausted source leaves a vacancy, the next unevaluated candidate in adaptive-prior order fills it.
The recorded main runs use no random-selection slots.
This construction gives imagination direct influence over only half of the real batch while retaining a path driven by accumulated real feedback.
The safeguard is analyzed formally in Proposition~\ref{prop:dual_rank}.

\subsection{Closed-Loop Evaluation and Feedback (Lines 12--15)}

Each selected configuration is evaluated over ten parallel environment instances with the fixed seeds described in Appendix~\ref{app:seeds}.
At every environment step, the victim computes the clean action for diagnostics, the attack perturbs the current image, and the frozen victim executes the action induced by the adversarial observation.
The evaluator records adversarial return, action instability, runtime, rollout variability, and success when the task exposes a success signal.
These measurements produce the real Utility $U(c)$.
Line 13 appends $(c,U(c))$ to $\mathcal{T}$ and, in the full method, writes the complete trial to $\mathcal{H}$.

Line 15 updates the proposal prior with two signal sets: the real Utilities of the current batch and imagination scores discounted by $0.25$.
More generally, define
\begin{equation}
\mathcal{X}_t=
\{(c,U(c)):c\in\mathcal{S}_t\}
\cup
\{(c,\delta S_{\mathrm{imag}}(c)):c\in\mathcal{P}_t\}.
\end{equation}
For each $(c_i,x_i)\in\mathcal{X}_t$, the combined signals are standardized and exponentiated to obtain
\begin{equation}
a_i=\frac{\exp((x_i-\bar{x})/(\sigma_x+10^{-6}))}
{\sum_j\exp((x_j-\bar{x})/(\sigma_x+10^{-6}))}.
\end{equation}
The implemented update for every $c\in\mathcal{C}$ is
\begin{equation}
\label{eq:implemented_dual_update}
w_{t+1}(c)=\operatorname{clip}\!\left(
w_t(c)\prod_i[1+\gamma a_i\kappa(c,c_i)],10^{-8},10^8
\right).
\end{equation}
The kernel is
\begin{equation}
\begin{split}
\kappa(c,c_i)={}&
\mathbb{I}[\tau=\tau_i]
+0.5\mathbb{I}[g=g_i]
+0.5\mathbb{I}[\alpha=\alpha_i]\\
&+0.5\exp\left(-\left|\log\frac{\epsilon+10^{-6}}{\epsilon_i+10^{-6}}\right|\right)\\
&+0.4\exp\left(-\frac{|n-n_i|}{\max(n,n_i,1)}\right)\\
&+0.3\exp\left(-\frac{|H-H_i|}{\max(H,H_i,1)}\right),
\end{split}
\end{equation}
where $g$ is the attack stage.
Stage and horizon are fixed in the reported main search and therefore do not affect its comparisons.
Clipping the weights to a finite positive interval prevents numerical overflow and preserves nonzero support.
This dual-signal update is an online update of the current search state.
It does not write imagination scores or proposal weights to $\mathcal{H}$.

\subsection{Termination, Return Value, and Edge Cases (Lines 16--17)}

The last round sets its real batch size to $\min(K,N_{\mathrm{real}}-|\mathcal{T}|)$, so a nonempty search never exceeds the real-evaluation budget.
Evaluated configurations are excluded from later candidate pools.
If a source cannot fill its quota, the refill rule preserves the requested pool size whenever unevaluated configurations remain.
If no candidate remains, the loop stops early.
Otherwise, the main setting performs exactly 16 real evaluations in four rounds.
Line 17 returns $\arg\max_{c\in\mathcal{T}}U(c)$.
Consequently, imagination can change which configurations are tested but cannot cause an unevaluated or imagination-only configuration to be reported as the final attack.

\subsection{Computational Cost}

Let $R=\lceil N_{\mathrm{real}}/K\rceil$, let $C_{\mathrm{atk}}$ be the cost of generating one attacked probe, $C_{\mathrm{rssm}}$ one imagined RSSM step, and $C_{\mathrm{env}}$ one full parallel closed-loop evaluation.
The per-search cost is
\begin{equation}
O\!\left(
R\left[B(C_{\mathrm{atk}}+H C_{\mathrm{rssm}})
+K C_{\mathrm{env}}+(B+K)|\mathcal{C}|\right]
\right),
\label{eq:algorithm_cost}
\end{equation}
where the final term is a conservative bound for propagating real and imagined signals across the finite configuration space.
The search state requires $O(|\mathcal{C}|+N_{\mathrm{real}}+B)$ memory, excluding the persistent history and victim parameters.
Because environment interaction usually dominates short latent rollouts, IGCS is intended to allocate the fixed real budget more effectively, not to make candidate scoring free.

\section{Theoretical Analysis}
\label{app:theory}

This section analyzes the two sides of the dual-use view developed in the main paper: internal world-model signals define candidate quality, and latent imagination guides which candidates receive real evaluation.
We model the finite configuration space and mixed selection rule explicitly.
It provides sufficient conditions for finite-budget improvement rather than a claim of global optimization.

\subsection{Setup}

Let $\mathcal{C}$ be the finite attack-configuration space and let $U(c)$ denote the population real-rollout Utility of $c\in\mathcal{C}$.
For tolerance $\eta\geq0$, define the set of $\eta$-effective attacks as
\begin{equation}
\mathcal{G}_{\eta}=\{c\in\mathcal{C}:U(c)\geq U^\star-\eta\},
\qquad U^\star=\max_{c\in\mathcal{C}}U(c).
\label{eq:effective_set}
\end{equation}
At search round $t$, let $q_t$ be the distribution induced by the QBAS proposal weights over unevaluated configurations and let $p_t=q_t(\mathcal{G}_{\eta})$.
IGCS assigns an imagination score $S(c)$ to a proposed candidate.
The score is an auxiliary ranking statistic.
The returned configuration is always selected by observed real Utility.

Because Utility and the imagination score have different units, the following statements use rescaled versions $\bar U,\bar S\in[0,1]$.
This rescaling is only an analytical device and is distinct from the per-round standardization in the implementation.
It does not assume that imagined quantities are unbiased return estimates.

\subsection{When Imagination Screening Preserves Strong Attacks}

The first result states the calibration condition under which ranking by imagination cannot move arbitrarily far from the real optimum.

\begin{assumption}[Uniform screening error]
\label{ass:screening}
There exists $\kappa\geq0$ such that
\begin{equation}
\sup_{c\in\mathcal{P}}|\bar S(c)-\bar U(c)|\leq\kappa
\label{eq:screening_error}
\end{equation}
for the candidate pool $\mathcal{P}$ in a search round.
\end{assumption}

\begin{proposition}[Near-optimality of imagination screening]
\label{prop:screening}
Under Assumption~\ref{ass:screening}, let $\hat c_S\in\arg\max_{c\in\mathcal{P}}\bar S(c)$ and $c^\star_{\mathcal{P}}\in\arg\max_{c\in\mathcal{P}}\bar U(c)$.
Then
\begin{equation}
\bar U(\hat c_S)\geq \bar U(c^\star_{\mathcal{P}})-2\kappa.
\label{eq:screening_bound}
\end{equation}
\end{proposition}

\begin{proof}
By optimality of $\hat c_S$ under $\bar S$ and Eq.~\eqref{eq:screening_error},
\begin{equation}
\bar U(\hat c_S)\geq\bar S(\hat c_S)-\kappa
\geq\bar S(c^\star_{\mathcal{P}})-\kappa
\geq\bar U(c^\star_{\mathcal{P}})-2\kappa.
\end{equation}
\end{proof}

The bound is deliberately conditional.
Adversarial observations may take the learned dynamics outside its calibrated region, in which case $\kappa$ can be large.
IGAS therefore assigns only half of the real-evaluation slots to the imagination ranking.

\subsection{Dual-Signal Proposal Refinement}

To describe the QBAS weight update, define two Gibbs reference distributions
\begin{equation}
q_{U,\zeta}(c)=\frac{\exp(\zeta\bar U(c))}{Z_U},
\qquad
q_{S,\zeta}(c)=\frac{\exp(\zeta\bar S(c))}{Z_S},
\label{eq:gibbs_refs}
\end{equation}
where $\zeta\geq0$ and the $Z$ terms normalize over $\mathcal{C}$.
The real implementation propagates standardized real and imagined signals to nearby configurations through a similarity kernel.
We abstract the resulting target as
\begin{equation}
q^\star_{\omega,\zeta}=\omega q_{U,\zeta}+(1-\omega)q_{S,\zeta},
\qquad \omega\in[0,1].
\label{eq:dual_reference}
\end{equation}
Let $r_U=q_{U,\zeta}(\mathcal{G}_{\eta})$, $r_S=q_{S,\zeta}(\mathcal{G}_{\eta})$, and $r_\omega=\omega r_U+(1-\omega)r_S$.
An idealized correction of strength $\gamma\geq0$ is
\begin{equation}
\mathcal{Q}_{\gamma}(q_t)
=\frac{q_t+\gamma q^\star_{\omega,\zeta}}{1+\gamma}.
\label{eq:correction_operator}
\end{equation}

\begin{proposition}[Effective-set mass under a dual-signal update]
\label{prop:dual_update}
The ideal update in Eq.~\eqref{eq:correction_operator} satisfies
\begin{equation}
\mathcal{Q}_{\gamma}(q_t)(\mathcal{G}_{\eta})-p_t
=\frac{\gamma}{1+\gamma}(r_\omega-p_t).
\label{eq:mass_gain}
\end{equation}
For $\gamma>0$, it increases the probability of proposing an $\eta$-effective attack if $r_\omega>p_t$.
\end{proposition}

\begin{proof}
Evaluating Eq.~\eqref{eq:correction_operator} on $\mathcal{G}_{\eta}$ gives $(p_t+\gamma r_\omega)/(1+\gamma)$.
Subtracting $p_t$ yields Eq.~\eqref{eq:mass_gain}.
\end{proof}

This condition exposes the role of the real-feedback branch when imagination is imperfect.
For $\gamma>0$, if $r_U>p_t$ and $r_S<p_t$, the update still improves effective-set mass whenever
\begin{equation}
\omega(r_U-p_t)>(1-\omega)(p_t-r_S).
\label{eq:compensation}
\end{equation}
Thus, a useful real-Utility signal can compensate for a misranked imagination signal.
An imagination-only update does not have this safeguard.

The implemented kernel update and finite feedback need not equal $\mathcal{Q}_{\gamma}$.
Suppose instead that
\begin{equation}
q_{t+1}(\mathcal{G}_{\eta})
\geq \mathcal{Q}_{\gamma}(q_t)(\mathcal{G}_{\eta})-\xi_t,
\label{eq:noisy_update}
\end{equation}
where $\xi_t\geq0$ collects approximation error due to partial evaluation, score noise, and similarity propagation.

\begin{corollary}[Sufficient noisy-update condition]
\label{cor:noisy}
The realized update has $q_{t+1}(\mathcal{G}_{\eta})>p_t$ whenever
\begin{equation}
\xi_t<\frac{\gamma}{1+\gamma}(r_\omega-p_t).
\label{eq:noisy_condition}
\end{equation}
\end{corollary}

\begin{proof}
Combine Eqs.~\eqref{eq:mass_gain} and~\eqref{eq:noisy_update}.
\end{proof}

\subsection{Dual-Rank Selection and Finite-Budget Discovery}

IGAS allocates real evaluations to both the imagination ranking and the adaptive-prior ranking.
Let $E_{I,t}$ be the event that the imagination-ranked quota contains an element of $\mathcal{G}_{\eta}$, and define $E_{P,t}$ analogously for the proposal-ranked quota after duplicate removal and refill.
Write $h_{I,t}=\Pr(E_{I,t})$ and $h_{P,t}=\Pr(E_{P,t})$, where the probability is over candidate proposal and attack randomness.

\begin{proposition}[Dual-rank safeguard]
\label{prop:dual_rank}
The probability $h_t$ that the mixed real-evaluation batch contains an $\eta$-effective configuration satisfies
\begin{equation}
h_t=\Pr(E_{I,t}\cup E_{P,t})
\geq\max\{h_{I,t},h_{P,t}\}.
\label{eq:dual_rank_bound}
\end{equation}
If the two branch-hit events are independent, then
\begin{equation}
h_t=1-(1-h_{I,t})(1-h_{P,t}).
\label{eq:independent_hit}
\end{equation}
\end{proposition}

\begin{proof}
Both $E_{I,t}$ and $E_{P,t}$ are subsets of their union, which proves Eq.~\eqref{eq:dual_rank_bound}.
Under independence, apply the complement rule to the event that both branches miss.
\end{proof}

The first inequality requires no independence assumption.
It formalizes the limited guarantee intended by the mixed rule: within its reserved quotas, a weak imagination ranking cannot erase a hit supplied by the adaptive-prior branch, and vice versa.
It does not claim that splitting $K$ slots always dominates assigning all $K$ slots to the better ranking, which is unknown before real evaluation.

\begin{proposition}[Hitting time across rounds]
\label{prop:hitting}
Consider a process that continues until a hit. Let $T_\eta$ be the first search round whose real-evaluation batch intersects $\mathcal{G}_{\eta}$.
If $\Pr(E_{I,t}\cup E_{P,t}\mid\mathcal{H}_{t-1})\geq h>0$ for every pre-hit history $\mathcal{H}_{t-1}$, then
\begin{equation}
\Pr(T_\eta>R)\leq(1-h)^R,
\qquad
\mathbb{E}[T_\eta]\leq\frac{1}{h}.
\label{eq:hitting_time}
\end{equation}
\end{proposition}

\begin{proof}
Conditioning successively on each pre-hit history bounds the probability of missing for $R$ rounds by $(1-h)^R$.
Summing this tail bound over $R\geq0$ gives the expectation bound. The tail inequality also bounds the miss probability of a search that stops after a fixed number of rounds.
\end{proof}

An increase in proposal mass from Proposition~\ref{prop:dual_update} improves discovery only when the ranking-and-selection stage retains some of that mass.
Propositions~\ref{prop:dual_rank} and~\ref{prop:hitting} make this dependence explicit rather than treating every proposed configuration as a real evaluation.

\subsection{Finite-Episode Utility Estimation}

Experiments use an empirical Utility $\widehat U_m(c)$ from $m$ parallel episodes.
The return, action-instability, and variability terms make its exact sampling distribution task dependent, so we state the estimation result under a standard sub-Gaussian condition.

\begin{assumption}[Uniform sub-Gaussian Utility estimates]
\label{ass:utility}
For each $c\in\mathcal{C}$, $\widehat U_m(c)-U(c)$ is mean zero and $\sigma^2/m$-sub-Gaussian.
Runtime is either deterministic conditional on $c$ or included in $\sigma$.
\end{assumption}

\begin{proposition}[Uniform finite-episode bound]
\label{prop:finite_episode}
Under Assumption~\ref{ass:utility}, with probability at least $1-\delta$,
\begin{equation}
\begin{aligned}
|\widehat U_m(c)-U(c)|&\leq\zeta_m(\delta),\quad c\in\mathcal{C},\\
\zeta_m(\delta)&:=\sigma\sqrt{\frac{2\log(2|\mathcal{C}|/\delta)}{m}}.
\end{aligned}
\label{eq:uniform_utility}
\end{equation}
If $\hat c$ is empirically $\eta$-optimal, meaning
$\widehat U_m(\hat c)\geq\max_{c\in\mathcal{C}}\widehat U_m(c)-\eta$, then on the same event
\begin{equation}
U(\hat c)\geq U^\star-\eta-2\zeta_m(\delta).
\label{eq:empirical_optimality}
\end{equation}
\end{proposition}

\begin{proof}
The sub-Gaussian tail bound gives
$\Pr(|\widehat U_m(c)-U(c)|>x)\leq2\exp(-mx^2/(2\sigma^2))$.
A union bound over $\mathcal{C}$ with $x=\zeta_m(\delta)$ proves Eq.~\eqref{eq:uniform_utility}.
Let $c^\star\in\arg\max_c U(c)$.
On this uniform event,
\begin{align}
U(\hat c)
&\geq\widehat U_m(\hat c)-\zeta_m(\delta)\\
&\geq\widehat U_m(c^\star)-\eta-\zeta_m(\delta)\\
&\geq U^\star-\eta-2\zeta_m(\delta).
\end{align}
\end{proof}

The bound separates estimation error from search coverage. For a returned configuration, the near-optimality conclusion also requires empirical near-optimality over the full configuration space.
Together, the results above explain when IGCS and QBAS can improve finite-budget discovery while identifying the two failure modes left open by the theory: imagination miscalibration and noisy proposal refinement.

\section{Result Provenance}
\label{app:original_provenance}

All main-comparison IGAS values, including the 400 selected configurations and the suite--model aggregates, come from the final fixed-source-quota implementation.
The budget, module, and defense analyses use explicitly labeled variants of the same implementation.
The qualitative rollouts replay configurations returned by its main search.
The main comparison uses only the final IGAS runs, the five-seed WMAttack reproduction runs, and the stated fixed-attack evaluations.

The run-level analyses in Appendices~\ref{app:weight_sensitivity} and~\ref{app:main_uncertainty} use the available archived pairs.

\FloatBarrier
\section{Additional Experiments and Analyses}
\label{app:additional_results}

The main comparison evaluates the complete search procedures with their original configuration libraries and persistent histories. The controlled studies below examine shared libraries, search objectives, imagination, and real-evaluation budgets. We also analyze sensitivity and paired uncertainty using the main-run logs.

\subsection{Controlled Evaluation Protocol}
\label{app:controlled_protocol}

The controlled studies use DreamerV3 and R2-Dreamer on four tasks spanning DMC (Reacher Easy, Walker Walk) and MetaWorld (Reach, Window Open). The full comparison covers all eight model--task combinations with five search seeds per combination. Component and 32-evaluation studies use Reacher Easy and Window Open and retain both models. The reward-drop ablation uses the two search seeds reported in the author response. The other reported component and budget comparisons use five search seeds. Each model--task search starts with an empty history and uses the same fixed victim checkpoint across methods. Unless specified otherwise, the search budget is 16 real candidate evaluations, with four evaluations per round. Each candidate is measured over ten episodes initialized with seeds 21--30. After selection, the returned configuration is evaluated on ten further episodes initialized with seeds 1021--1030. These independent-seed evaluations are excluded from search feedback and the real-candidate budget.

The standard library contains APGD-CE, APGD-DLR, FAB, Square, and PhysCond-WMA. The expanded library adds the eleven architecture-aware objectives used in the main IGAS experiments. The controlled searches reuse the submitted attack implementations through a shared evaluation interface. Sharing this library gives both methods the same domain of attack families, perturbation budgets, optimizer iteration counts, and allocation rules. With the domains in Appendix~\ref{app:experimental_details}, the standard and expanded libraries contain 400 and 1280 configurations, respectively. The main-text IGAS library has 1200 configurations because it excludes PhysCond-WMA. The controlled WMAttack reproduction uses Qwen2.5-3B-Instruct \citep{yang2024qwen25} for language proposals. The main comparison uses the Llama-3.1-8B-Instruct reproduction described in Appendix~\ref{app:experimental_details}. Utility includes measured runtime, so variation in hardware or concurrent workload can affect comparisons of Utility. We report candidate counts separately from wall-clock cost, and reward drop provides a runtime-independent outcome.

\subsection{Shared Libraries and Optimization Objectives}
\label{app:shared_libraries}

We cross the two search methods and two libraries under two objectives. In the Utility condition, each search uses Eq.~\eqref{eq:utility} for its measured feedback and final selection. In the reward-drop condition, measured feedback and final selection use $D_R$ alone, and the reported outcome is independently evaluated $D_R$. Thus, execution time, action instability, and variability do not enter the real objective of the reward-drop search. IGAS retains the same auxiliary imagination score in both conditions.

\begin{table}[htbp]
\centering
\begin{tabular}{lrrrr}
\toprule
 & \multicolumn{2}{c}{Utility objective} & \multicolumn{2}{c}{Reward-drop objective} \\
\cmidrule(lr){2-3}\cmidrule(lr){4-5}
Library & IGAS Utility & WMAttack Utility & IGAS Drop (\%) & WMAttack Drop (\%) \\
\midrule
Standard & 0.3183 & 0.1649 & 85.28 & 81.83 \\
Expanded & 0.3629 & 0.2283 & 88.07 & 83.87 \\
\bottomrule
\end{tabular}
\caption{Independent-seed results for matched-space searches with 16 real evaluations. Each library--objective condition has 40 matched pairs spanning two victims, four tasks, and five search seeds.}
\label{tab:shared_search}
\end{table}

Both the library and the search procedure contribute to the observed gains (Table~\ref{tab:shared_search}). Library expansion raises WMAttack's mean Utility from 0.1649 to 0.2283 and its mean reward drop from 81.83\% to 83.87\% under their respective objectives. Within the expanded library, IGAS improves mean Utility by 0.1347 and mean reward drop by 4.20 percentage points over WMAttack. Within IGAS, changing the real objective from Utility to reward drop increases the independently measured mean reward drop from 85.29\% to 88.07\% in the expanded library. These comparisons support the use of architecture-aware targets even for a real-feedback search, and indicate that the IGAS search can improve attack effect when reward reduction is the sole real objective.

\subsection{Discovery at Fixed Real-Evaluation Budgets}
\label{app:fixed_budgets}

The 90\%-of-best target in the main text summarizes how quickly each method approaches a shared endpoint determined from the same pair of searches. To compare discovery at predetermined evaluation counts, we compute the maximum measured Utility among the first $b$ candidates in each trajectory and average over pairs. This measure uses the search environments. It can be negative when the measured benefits in Eq.~\eqref{eq:utility} are smaller than its penalties. Tables~\ref{tab:budget_prefix16} and~\ref{tab:budget_prefix32} present the 16- and 32-evaluation runs separately.

\begin{table}[htbp]
\centering
\begin{tabular}{rrrrr}
\toprule
 & \multicolumn{2}{c}{Standard library} & \multicolumn{2}{c}{Expanded library} \\
\cmidrule(lr){2-3}\cmidrule(lr){4-5}
Real evaluations $b$ & IGAS & WMAttack & IGAS & WMAttack \\
\midrule
4  & 0.2790 & $-0.2440$ & 0.2739 & $-0.1492$ \\
8  & 0.3187 & $-0.0578$ & 0.3181 & 0.0074 \\
12 & 0.3396 & 0.0735 & 0.3599 & 0.1578 \\
16 & 0.3504 & 0.1953 & 0.3724 & 0.2549 \\
\bottomrule
\end{tabular}
\caption{Mean best-so-far search Utility from 16-evaluation runs. The same 40 model--task--seed pairs are used at each evaluation count in each library.}
\label{tab:budget_prefix16}
\end{table}

\begin{table}[htbp]
\centering
\begin{tabular}{rrrr}
\toprule
Real evaluations $b$ & IGAS & WMAttack & IGAS pair wins \\
\midrule
4  & 0.3632 & $-0.1449$ & 20/20 \\
8  & 0.3930 & $-0.0642$ & 19/20 \\
12 & 0.4073 & 0.1198 & 19/20 \\
16 & 0.4274 & 0.2422 & 15/20 \\
32 & 0.4503 & 0.4700 & 7/20 \\
\bottomrule
\end{tabular}
\caption{Mean best-so-far search Utility in the expanded library for the 32-evaluation extension. Each row uses prefixes of the same 20 paired trajectories on Reacher Easy and Window Open. WMAttack was run in a later hardware and workload cohort, so the pairing controls real-candidate counts and task conditions.}
\label{tab:budget_prefix32}
\end{table}

In the four-task study, the mean best-so-far search Utility of IGAS after four real evaluations exceeds that of WMAttack after 16 in both shared libraries. The same pattern appears in the two-task extension. Together with the ranking and ablation evidence below, the curves support using imagination to find high-Utility configurations earlier when real evaluations are scarce. The mean best-so-far search Utility increases for both methods along the 32-evaluation trajectories. At 32 evaluations, WMAttack reaches higher mean Utility on the search environments, while independent reevaluation of the selected configurations gives mean Utilities of 0.4298 for IGAS and 0.4121 for WMAttack. The early lead and the reduced gap at larger budgets are consistent with a smaller marginal benefit from screening as more candidates can be evaluated directly.

\subsection{Imagination Ranking and Channel Diagnostics}
\label{app:ranking_validation}

For each of the eight model--task combinations, we sample 32 configurations uniformly without replacement from the expanded library and measure both their imagination scores and their real outcomes. Every sampled candidate receives a real evaluation. The mean within-panel Spearman correlation is 0.482 with reward drop and 0.395 with Utility. The respective panel ranges are 0.196--0.708 and 0.139--0.623. This establishes positive rank association across the sampled panels; individual candidate predictions remain noisy.

We also trace the origin of the real-evaluated candidates from 16 Utility searches across the eight combinations and the first two search seeds. Over 64 rounds, the candidates admitted by imagination rank average 0.1524 real Utility, and those admitted through the adaptive prior average $-0.0031$. Ten of the sixteen final winners enter through the imagination channel and six through the prior channel. The two channels operate on shared candidate pools with overlap resolved by the allocation rule, so this comparison describes the candidates actually admitted. The uniformly sampled panels provide a separate assessment of ranking without conditioning on admission.

\subsection{Dual-Rank Allocation and Dual-Signal Updates}
\label{app:component_controls}

Dual-rank allocation gives both the imagination and adaptive-prior rankings a role in selecting candidates for real evaluation. Dual-signal updating lets real measurements and imagined rankings shape later proposals. We study the allocation and update pathways with the original DreamerV3 ablation and with additional controlled comparisons across both models and suites.

\begin{table}[htbp]
\centering
\begin{tabular}{lrrrr}
\toprule
Setting & Imagination + prior slots & Utility & Drop (\%) & Time (s) \\
\midrule
Full IGAS & $2+2$ & 0.3656 & 90.24 & 92.3 \\
All slots by imagination rank & $4+0$ & 0.3672 & 89.64 & 89.9 \\
Without IGCS & $0+4$ & 0.3321 & 90.16 & 125.6 \\
\bottomrule
\end{tabular}
\caption{Selection controls on the original four-task DreamerV3 DMC ablation. Each condition averages 20 searches. Time is the real evaluation runtime of the selected attack. The $0+4$ setting disables imagination screening and its feedback. The original $4+0$ setting feeds back the four highest imagined scores per round.}
\label{tab:selection_controls}
\end{table}

The original ablation covers Reacher Easy, Walker Walk, Ball-in-Cup Catch, and Cartpole Swingup. We report all five search seeds per task. With IGCS, the selected configurations use 5.8 nominal optimizer iterations on average, versus 8.6 without IGCS, and take 92.3 versus 125.6 seconds to evaluate at comparable reward drops (Table~\ref{tab:selection_controls}). The selected families and perturbation settings can also change across variants. IGCS changes which candidates reach real evaluation and can affect future proposals. The final selection still maximizes measured Utility over the candidates evaluated by each variant.

\begin{table}[htbp]
\centering
\begin{tabular}{lrr}
\toprule
Variant & Independent-seed Utility & Independent-seed Drop (\%) \\
\midrule
\multicolumn{3}{l}{\emph{Utility objective}} \\
Full IGAS & 0.3755 & 88.30 \\
Without IGCS & 0.3777 & 88.39 \\
Without imagined updates & 0.4016 & 87.96 \\
All slots by imagination rank & 0.4032 & 87.89 \\
\midrule
\multicolumn{3}{l}{\emph{Reward-drop objective}} \\
Full IGAS & -- & 92.41 \\
Without IGCS & -- & 89.55 \\
\bottomrule
\end{tabular}
\caption{Component controls at 16 real evaluations in the expanded library. Both objectives use Reacher Easy and Window Open with two victims. The Utility results average 20 searches per variant over five search seeds. The reward-drop results average eight matched pairs across search seeds 0 and 1.}
\label{tab:controlled_components}
\end{table}

Disabling only imagined updates preserves mixed allocation. With those updates active, reward drop increases from 87.96\% to 88.30\%, while mean Utility falls from 0.4016 to 0.3755 (Table~\ref{tab:controlled_components}). The two metrics reflect different trade-offs on this subset. The comparison between the two variants without imagined updates provides a complementary allocation control: retaining mixed allocation increases mean Utility from 0.3777 to 0.4016 while slightly reducing reward drop. When reward drop is the sole search objective, full IGAS also achieves a higher mean reward drop than the variant without IGCS on the two ablation tasks (Table~\ref{tab:controlled_components}).

We additionally evaluated full IGAS and the no-IGCS variant under the Utility objective with 32 evaluations on the same two tasks. The full-IGAS trajectories are those in Table~\ref{tab:budget_prefix32}. Their independent-seed Utilities are 0.4298 and 0.4306, with reward drops of 88.81\% and 90.16\%, respectively. As a further diagnostic, selecting the largest logged reward drop among the 16 real trials in each original DreamerV3 search yields mean drops of 91.77\% with IGCS and 90.94\% without IGCS. These last two values describe candidates retained in the original Utility-search logs, without independent reevaluation of the reselected configurations.

\subsection{Sensitivity to Scoring Weights}
\label{app:weight_sensitivity}

The IGCS weights in Appendix~\ref{app:experimental_details} were set heuristically from the Utility terms and the world model's structure, without tuning on the final evaluation tasks. In the uniformly sampled panels, multiplying one coefficient at a time by 0.5 or 2 gives mean Spearman correlations of 0.308--0.503 with real Utility and 0.396--0.582 with real reward drop. The ranking remains informative over these perturbations, and the highest correlation can occur at a different setting from the fixed weights. This analysis reuses the same candidates and their measured outcomes.

The Utility weights follow WMAttack. We recompute Utility with a different time coefficient for all real trials in the main comparisons, and select each method's best candidate under the revised score. Table~\ref{tab:time_weight} shows the resulting mean Utility differences. Halving the coefficient retains positive differences on both suites. At zero time weight, the difference changes sign on DMC; the resulting score still includes action instability and variability. The reward-drop-only experiment in Appendix~\ref{app:shared_libraries} runs separate searches under an objective that removes all three auxiliary terms.

\begin{table}[htbp]
\centering
\begin{tabular}{rrr}
\toprule
Time coefficient $\omega_T$ & DMC & MetaWorld \\
\midrule
0.150 & 0.0787 & 0.1204 \\
0.075 & 0.0379 & 0.0779 \\
0.000 & $-0.0127$ & 0.0253 \\
\bottomrule
\end{tabular}
\caption{IGAS minus WMAttack mean Utility after reselecting from candidates already evaluated in the archived main runs. This analysis holds the set of evaluated candidates fixed.}
\label{tab:time_weight}
\end{table}

\subsection{Paired Utility in the Main Evaluation}
\label{app:main_uncertainty}

The main-run records contain 400 pairs matched by suite, model, task, and search seed. IGAS wins 348 pairs (87.0\%) and the paired mean Utility gain is 0.0996, with a 95\% percentile bootstrap interval of [0.0834, 0.1132]. The corresponding interval for the win fraction is [83.50\%, 90.25\%]. We resample aligned search-seed blocks with replacement and enumerate all $5^5=3125$ ordered resamples. Each block contains the outcomes at one search seed for all suites, models, and tasks. This preserves the dependence created by reusing histories across tasks. For each suite--model group, Table~\ref{tab:paired_uncertainty} reports a separate percentile interval from 5000 draws of five within-group seed blocks. The intervals condition on the task set, trained victim checkpoints, and task order.

\begin{table}[htbp]
\centering
\begin{tabular}{llrr}
\toprule
Suite & Victim & Mean Utility difference & 95\% paired interval \\
\midrule
DMC       & DreamerV3     & 0.1370 & [0.0928, 0.1811] \\
DMC       & R2-Dreamer    & 0.0380 & [0.0162, 0.0598] \\
DMC       & Dreamer-Pro   & 0.0679 & [0.0441, 0.0918] \\
DMC       & Dreamer-InfoNCE & 0.0719 & [0.0439, 0.0982] \\
MetaWorld & DreamerV3     & 0.1098 & [0.0781, 0.1404] \\
MetaWorld & R2-Dreamer    & 0.1338 & [0.1030, 0.1646] \\
MetaWorld & Dreamer-Pro   & 0.1169 & [0.0963, 0.1414] \\
MetaWorld & Dreamer-InfoNCE & 0.1214 & [0.0955, 0.1482] \\
\bottomrule
\end{tabular}
\caption{Search-seed block bootstrap estimates for IGAS minus WMAttack Utility from the archived paired records. Each suite--model group contains 50 paired outcomes.}
\label{tab:paired_uncertainty}
\end{table}

\subsection{Baseline Reproduction and Fixed Objectives}
\label{app:baseline_checks}

We implemented WMAttack from its published description. On ten common DreamerV3 DMC tasks, the archived reproduction runs average 79.90\% reward drop and 0.2166 Utility, compared with 60.43\% and 0.1413 in the reference results. This comparison checks the scale of the paper-based reproduction on shared tasks. We also reproduced the ARB4WM protocol and recovered its published normalized area under the curve scores to the reported three-decimal precision for all eight suite--model groups.

For a separate fixed-objective comparison, we evaluate the ARB4WM objectives with full-frame projected gradient-sign updates, a fixed $\ell_\infty$ bound of $20/255$, ten steps, and no random start. We include a latent-trajectory drift objective as an additional control. These controls use the same victims, tasks, and independent evaluation seeds as the shared-library comparisons. Table~\ref{tab:fixed_objectives} compares each fixed configuration with a search that optimizes reward drop alone over the expanded library. The search can choose both the objective and its configuration.

\begin{table}[htbp]
\centering
\begin{tabular}{lr}
\toprule
Attack or search & Independent-seed Drop (\%) \\
\midrule
Fixed policy divergence & 69.67 \\
Fixed policy entropy & 66.33 \\
Fixed value minimization & 74.01 \\
Fixed latent deviation & 72.21 \\
Fixed dynamics divergence & 80.63 \\
Fixed latent drift & 82.31 \\
IGAS, maximizing reward drop & 88.07 \\
\bottomrule
\end{tabular}
\caption{Fixed-objective controls and reward-drop search results on the four-task controlled evaluation. Each row averages 40 matched model--task--seed outcomes.}
\label{tab:fixed_objectives}
\end{table}

\end{document}